\documentclass{article}

\usepackage[final]{tackling_climate_workshop_style}

\usepackage[utf8]{inputenc}
\usepackage[T1]{fontenc}
\usepackage{amsmath}
\usepackage{booktabs}
\usepackage{graphicx}
\usepackage{microtype}
\usepackage{xcolor}
\usepackage{hyperref}
\usepackage{url}
\usepackage{tikz}
\usetikzlibrary{positioning,arrows.meta,calc}

\title{Auditing Causal Teleconnections: An Identification-First Framework for Regional SST and Extreme Precipitation in ERA5}

\author{%
  Pradyumna Sripada \quad Nate Sheibley \quad Tiffany Soerianto \quad
  Suditi Singh \quad Anirudh Yetikuri \\
  University of California, San Diego
}

\begin{document}

\maketitle

\begin{abstract}
Observational studies routinely link sea-surface temperature (SST) variability to extreme precipitation in the western United States, but a correlation is not a causal estimand, and causal-discovery algorithms applied to coupled ocean--atmosphere data rest on assumptions (acyclicity, no hidden confounding) that such systems often violate. We propose an \emph{identification-first} workflow in which causal discovery is advisory: discovery output is projected onto an explicit graph, the adjustment set is derived from that graph with Pearl's backdoor criterion, and the resulting estimate must survive a fixed battery of falsification, holdout, and sensitivity checks before it is reported. We demonstrate the workflow on ERA5 monthly reanalysis (1979--2023) for two western-US regions. The target estimand is the risk difference in 90th-percentile precipitation extremes caused by warm regional SST anomalies during the October--March (ONDJFM) cool season in the Pacific Northwest. Inverse-probability weighting (IPW) estimates 0.146 (95\% CI 0.026, 0.237) and a doubly robust (DR) estimator 0.160 (95\% CI 0.040, 0.245). The effect remains positive in a 2000--2023 temporal holdout with nuisance models fit on 1979--1999 (IPW 0.180; DR 0.066), is null in California, and does not survive broad, non-graph-based covariate adjustment. These boundaries are reported as results, not omissions: the contribution is a transparent template for stating what a climate-ML causal claim does and does not support.
\end{abstract}

\section{Introduction}

Extreme precipitation drives flood risk, infrastructure planning, and water-supply management in the western United States. SST, the El Ni\~no--Southern Oscillation (ENSO), and mid-tropospheric circulation all covary with North American hydroclimate \citep{ropelewski1986north,dettiger2011climate}, and such teleconnections are increasingly studied with machine learning. Yet a teleconnection map does not say what would happen to extreme-precipitation risk if regional SST were warmer, holding the rest of the system's causal structure fixed. Answering that requires an explicit treatment, outcome, population, adjustment strategy, and validation procedure.

Causal discovery methods such as PCMCI+ \citep{runge2019detecting,runge2020discovering} have made it practical to learn graphs from climate time series \citep{ebertuphoff2012causal,kretschmer2016using,runge2019inferring}. A tempting workflow is to run discovery and adjust for whatever the learned graph implies. We argue this is fragile for coupled ocean--atmosphere systems: feedbacks violate acyclicity, monthly aggregation merges processes acting at different speeds, and known physical links may be missed or reversed. We therefore \emph{decouple} discovery from identification. Discovery output is treated as evidence to be reconciled with domain knowledge, not as the graph that licenses adjustment, and every step from discovery output to final estimate is documented so that it can be inspected and perturbed.

\begin{figure}[t]
\centering
\begin{tikzpicture}[
  stage/.style={draw, rounded corners=2pt, align=center, font=\scriptsize,
                minimum height=1.15cm, text width=2.25cm, inner sep=2pt},
  note/.style={draw, dashed, rounded corners=2pt, align=center, font=\scriptsize,
               text width=6.2cm, inner sep=3pt},
  arr/.style={-{Stealth[length=4pt]}, thick},
  node distance=0.36cm]
\node[stage, fill=gray!10] (d) {\textbf{1. Discovery}\\PCMCI+ and\\VARLiNGAM\\(exploratory only)};
\node[stage, right=of d, fill=blue!8] (p) {\textbf{2. Projection}\\lag-0 links, no\\self-edges, no cycles};
\node[stage, right=of p, fill=blue!8] (i) {\textbf{3. Identification}\\backdoor criterion\\$\Rightarrow$ adjust \texttt{z500}};
\node[stage, right=of i, fill=green!8] (e) {\textbf{4. Estimation}\\IPW and DR,\\block bootstrap};
\node[stage, right=of e, fill=orange!10] (v) {\textbf{5. Validation}\\placebo, holdout,\\graph and covariate\\sensitivity};
\path ($(p.north)!0.5!(i.north)$) ++(0,0.95) node[note] (b)
  {\textbf{Domain backbone} (physical prior): \texttt{nino34}$\to$\texttt{sst}, \texttt{nino34}$\to$\texttt{z500}, \texttt{sst}$\to$\texttt{tp}, \texttt{z500}$\to$\texttt{tp}};
\draw[arr, dashed] (d) -- (p);
\draw[arr] (p) -- (i);
\draw[arr] (i) -- (e);
\draw[arr] (e) -- (v);
\draw[arr] (b.south -| p.north) -- (p.north);
\draw[arr] (b.south -| i.north) -- (i.north);
\end{tikzpicture}
\caption{Identification-first workflow. Discovery output (dashed arrow) is advisory: it is projected to a contemporaneous acyclic graph and merged with a physically motivated backbone, and only the merged graph determines the adjustment set. Every estimate then passes the same validation battery.}
\label{fig:workflow}
\end{figure}
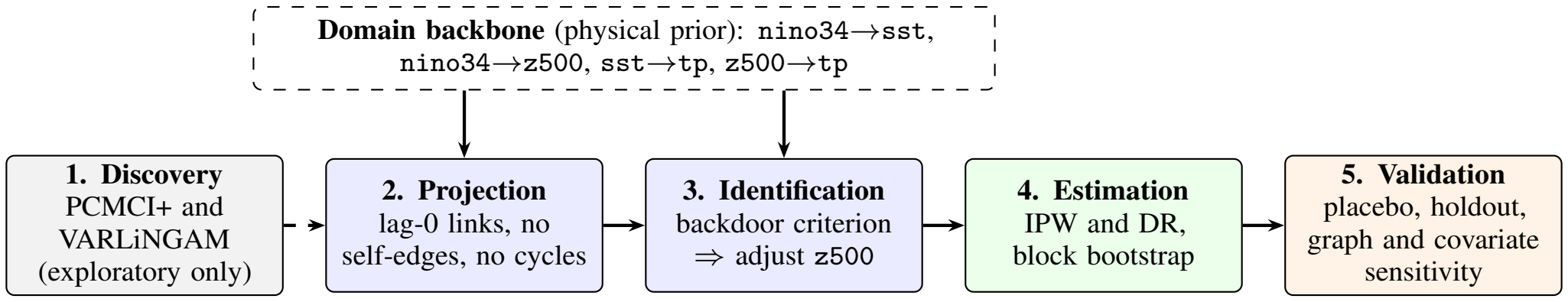

Our contributions are:
(i) an identification-first workflow (Figure~\ref{fig:workflow}) that separates discovery, graph projection, identification, estimation, and validation, and makes the hand-offs between them explicit;
(ii) a fixed validation battery (placebo, temporal holdout, graph perturbation, adjustment-set sensitivity, and overlap diagnostics) that a causal claim must pass before it is reported; and
(iii) a case study showing a positive effect of warm regional SST on cool-season extreme-precipitation risk in the Pacific Northwest, together with the regions, seasons, and adjustment choices under which that effect disappears.

\section{Data and estimand}

We use ERA5 monthly reanalysis for 1979--2023 \citep{hersbach2020era5}. Regional monthly series are built for the Pacific Northwest (45--50$^\circ$N, 125--115$^\circ$W) and California (Appendix Figure~\ref{fig:domain_app}). Variables are total precipitation (\texttt{tp}), SST averaged over the regional box (\texttt{sst}), 2\,m air temperature (\texttt{t2m}), top-layer volumetric soil moisture (\texttt{swvl1}), 500\,hPa geopotential height (\texttt{z500}), 850\,hPa zonal and meridional wind (\texttt{u850}, \texttt{v850}), and the Ni\~no~3.4 ENSO index (\texttt{nino34}).

Monthly aggregation is standard for seasonal teleconnection analysis \citep{ropelewski1986north,dettiger2011climate}: it averages out synoptic weather noise, matches the native cadence of the Ni\~no~3.4 index, and aligns with a seasonal estimand. The trade-off is that monthly panels cannot resolve the storm-scale mechanisms, such as atmospheric rivers, that deliver individual extremes \citep{dettiger2011climate}.

The treatment \texttt{sst\_warm} indicates a regional SST anomaly of at least 0.5\,K. The outcome \texttt{tp\_extreme} indicates a monthly precipitation anomaly above the regional 90th percentile. The primary estimand is the average causal effect (ACE), expressed as the risk difference $P(Y{=}1 \mid do(T{=}1)) - P(Y{=}1 \mid do(T{=}0))$ with $T=\texttt{sst\_warm}$ and $Y=\texttt{tp\_extreme}$, over Pacific Northwest ONDJFM months (Table~\ref{tab:estimand}).

\begin{table}[t]
\centering
\small
\caption{Primary design and validation summary.}
\label{tab:estimand}
\begin{tabular}{ll}
\toprule
Item & Specification \\
\midrule
Region and season & Pacific Northwest, ONDJFM (October--March) \\
Treatment & \texttt{sst\_warm}: regional SST anomaly $\geq 0.5$ K \\
Outcome & \texttt{tp\_extreme}: precipitation anomaly above regional 90th percentile \\
Sample size & 270 ONDJFM months (1979--2023) \\
Adjustment set & \texttt{z500} (500 hPa geopotential height) \\
Uncertainty & 2,000 moving-block bootstrap replicates (12-month blocks) \\
Temporal holdout & Fit 1979--1999 water years (126 mo.); evaluate 2000--2023 (144 mo.) \\
\bottomrule
\end{tabular}
\end{table}

\paragraph{Anomalies, stationarity, and data caveats.}
All fields enter as monthly anomalies relative to a 1979--2010 climatology, which removes the seasonal cycle. Augmented Dickey--Fuller (ADF) tests reject a unit root for every 540-month series ($p < 10^{-3}$), while KPSS tests \citep{kwiatkowski1992testing} detect low-frequency persistence in \texttt{t2m}, \texttt{swvl1}, \texttt{z500}, and Pacific Northwest SST (Appendix Table~\ref{tab:stationarity_app}). We therefore compute all confidence intervals with a moving block bootstrap \citep{kunsch1989jackknife}. Two data caveats bound the analysis. First, ERA5 precipitation is a model forecast product constrained by assimilated observations rather than a direct measurement, so extremes inherit model biases. Second, by construction only about one month in ten is extreme, so the Pacific Northwest ONDJFM sample contains only a few dozen extreme events. 
Both caveats motivate the validation emphasis below.

\section{Identification-first workflow}
\label{sec:workflow}

\paragraph{Discovery (exploratory).} We run PCMCI+ \citep{runge2019detecting,runge2020discovering}, a conditional-independence method for autocorrelated time series, and VARLiNGAM \citep{shimizu2006linear,hyvarinen2010estimation}, a structural vector autoregression identified through non-Gaussianity (Appendix Figures~\ref{fig:pcmci} and \ref{fig:varlingam}). Both assume causal sufficiency and, for contemporaneous links, acyclicity; neither assumption is guaranteed for a coupled ocean--atmosphere system with feedbacks. We therefore use their output as evidence, not as the adjustment graph.

\paragraph{Projection.} To obtain a graph compatible with a monthly panel estimand, we drop self-edges, retain contemporaneous (lag-0) links, and add them one at a time while rejecting any edge that would create a directed cycle. Edges are visited in ascending $p$-value order. This ordering is only a deterministic rule for deciding which edge is dropped when two edges conflict; it is not a ranking of effect strength, and the resulting graph is one of several acyclic projections consistent with the discovery output.

\paragraph{Reconciliation with a domain backbone.} The projected graph is merged with a five-edge physical backbone: \texttt{nino34 -> z500}, \texttt{nino34 -> sst}, \texttt{z500 -> tp}, \texttt{sst -> tp}, and \texttt{tp -> tp\_extreme}. Discovery does not recover every backbone edge at lag 0; for example, PCMCI+ links \texttt{nino34} only to \texttt{sst} (Appendix Figure~\ref{fig:pcmci}). We read this as a limitation of contemporaneous discovery on monthly data rather than as evidence against well-established ENSO--circulation coupling. As a consequence, the adjustment set is driven primarily by the backbone. We make this explicit rather than presenting the graph as discovered, and we test the estimate under alternative graphs in Section~\ref{sec:robustness}.

\paragraph{Identification.} Adjustment sets follow Pearl's backdoor criterion \citep{pearl2009causality}. ENSO affects regional SST and, separately, affects precipitation through large-scale circulation, opening the backdoor path \texttt{sst <- nino34 -> z500 -> tp}. Conditioning on \texttt{z500} blocks this path while leaving the target channel \texttt{sst -> tp} open, so the estimand is interpreted conditional on contemporaneous circulation. Adding variables that the graph does not require (e.g., \texttt{t2m}, \texttt{swvl1}) risks conditioning on mediators or colliders. One untested assumption deserves emphasis: if warm SST itself alters regional circulation (\texttt{sst -> z500}), then \texttt{z500} is a mediator and our estimate is a controlled direct effect rather than a total effect.

\paragraph{Estimation.} We estimate the risk difference with inverse-probability weighting (IPW) \citep{rosenbaum1983central}, which reweights months by the inverse of their estimated probability of warm SST given \texttt{z500}, and with a doubly robust (DR) estimator \citep{robins1994estimation,econml}, which combines the propensity model with an outcome model and remains consistent if either is correctly specified. We report E-values \citep{vanderweele2017sensitivity}, the minimum strength of association an unmeasured confounder would need with both treatment and outcome to explain away the effect: 2.77 for the crude risk ratio and 5.48 for the graph-adjusted odds ratio (3.02, 95\% CI [1.37, 6.64]).

\section{Results}

\begin{figure}[t]
\centering
\includegraphics[width=\linewidth]{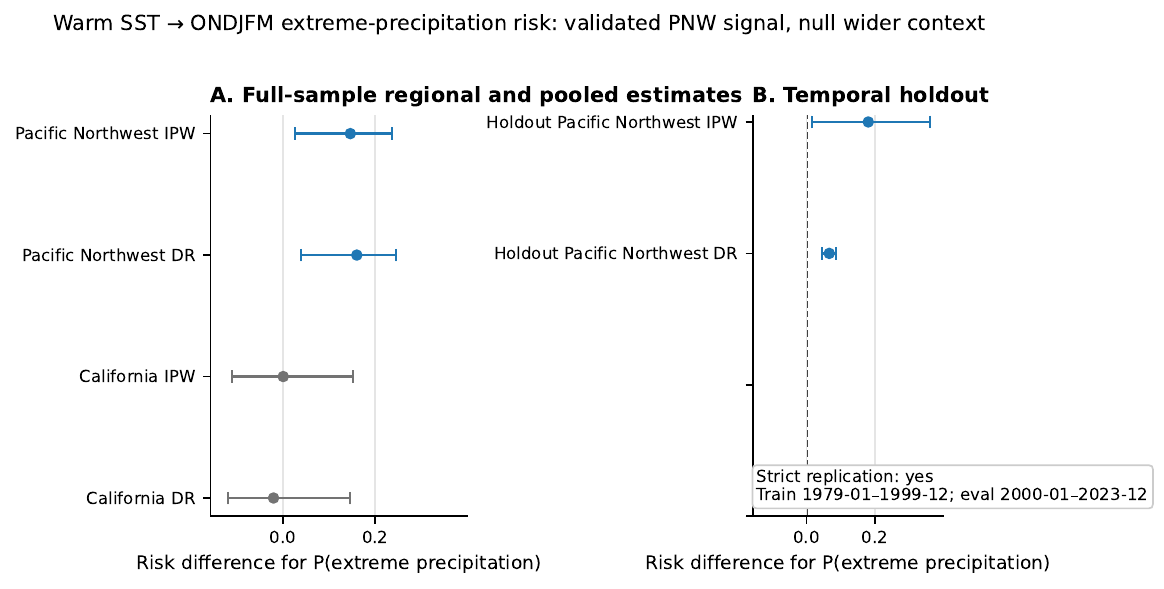}
\caption{Risk-difference estimates for the effect of warm regional SST on $P(\texttt{tp\_extreme}=1)$. Left: full sample. The Pacific Northwest effect is positive under IPW and DR; California and the pooled western-US stack are null. Right: temporal holdout (fit 1979--1999, evaluate 2000--2023), where both Pacific Northwest estimates remain positive.}
\label{fig:main-results}
\end{figure}

\begin{table}[t]
\centering
\small
\caption{Pacific Northwest ONDJFM and regional risk-difference estimates for $P(\texttt{tp\_extreme}=1)$ under warm regional SST. RD: risk difference.}
\label{tab:combined_results}
\begin{tabular}{lcccc}
\toprule
Context / Region & IPW RD & IPW 95\% CI & DR RD & DR 95\% CI \\
\midrule
Pacific Northwest (full sample)   & 0.146  & [0.026, 0.237]  & 0.160  & [0.040, 0.245] \\
Pacific Northwest (holdout 2000--2023) & 0.180  & [0.016, 0.361]  & 0.066  & [0.045, 0.085] \\
\midrule
California                        & 0.001  & [-0.109, 0.152] & -0.020 & [-0.119, 0.146] \\
Pooled western US                 & -0.007 & [-0.062, 0.054] & -0.015 & [-0.093, 0.062] \\
\bottomrule
\end{tabular}
\end{table}

\paragraph{Primary estimate.} In the full Pacific Northwest sample, warm regional SST raises the probability of an extreme-precipitation month by 0.146 under IPW (95\% CI [0.026, 0.237]) and 0.160 under DR (95\% CI [0.040, 0.245]) (Figure~\ref{fig:main-results}, Table~\ref{tab:combined_results}), against a baseline rate of roughly 0.1. Overlap is adequate: the effective-sample-size ratio (ESS/$n$) is 0.701, propensity scores span $[0.116, 0.408]$, and the 99th-percentile weight is 6.22 (Appendix Table~\ref{tab:diagnostics_app}).

\paragraph{Temporal holdout.} With nuisance models fit on 1979--1999 and evaluated on 2000--2023, IPW estimates 0.180 (95\% CI [0.016, 0.361]) and DR 0.066 (95\% CI [0.045, 0.085]). Both are positive and exclude zero, but the DR estimate is less than half its full-sample value, so we read the holdout as confirming the sign of the effect rather than its magnitude. Because the nuisance models are fit once on the training period, holdout intervals reflect resampling of evaluation months only and do not propagate training-period estimation error; the narrow DR interval in particular should be read as a lower bound on uncertainty. 

\paragraph{Regional boundaries.} The effect does not generalize across the western US. California yields IPW 0.001 (95\% CI [-0.109, 0.152]) and DR -0.020 (95\% CI [-0.119, 0.146]), and a pooled western-US stack is likewise null (IPW -0.007, DR -0.015).

\paragraph{Role of the adjustment set.} Table~\ref{tab:sensitivity} shows why graph-based adjustment matters. The crude model, with no adjustment, gives 0.094 with an interval spanning zero. Adjusting for \texttt{z500} alone yields 0.147 (95\% CI [0.051, 0.237]), matching IPW. Adding \texttt{nino34}, \texttt{t2m}, and \texttt{swvl1} without graphical justification yields -0.007 and sharply degrades overlap (ESS/$n$ = 0.198), consistent with over-adjustment under the assumed graph. Adding lagged circulation and ENSO controls, or an autoregressive \texttt{tp\_lag1} term, keeps the estimate positive and bounded away from zero.

\begin{table}[t]
\centering
\small
\caption{Baseline models and sensitivity checks for the Pacific Northwest ONDJFM estimand.}
\label{tab:sensitivity}
\begin{tabular}{lrr}
\toprule
Model / Variant & Risk difference & 95\% CI \\
\midrule
Crude logistic (\texttt{sst\_warm} only)            & 0.094  & [-0.008, 0.205] \\
Graph-adjusted logistic ($+\,$\texttt{z500})        & 0.147  & [0.051, 0.237] \\
Expanded logistic ($+\,$\texttt{nino34, t2m, swvl1}) & -0.007 & [-0.105, 0.100] \\
IPW $+$ lagged circulation/ENSO                      & 0.227  & [0.047, 0.449] \\
IPW $+$ autoregressive \texttt{tp\_lag1}             & 0.156  & [0.037, 0.282] \\
\bottomrule
\end{tabular}
\end{table}

\section{Robustness and limitations}
\label{sec:robustness}

\paragraph{Falsification and graph sensitivity.} A month-shuffle placebo, which breaks the temporal pairing of treatment and outcome, gives an IPW estimate of -0.005 (95\% CI [-0.101, 0.097]), as expected under no effect. Because the adjustment set rests largely on the backbone, we perturb it (Appendix Table~\ref{tab:backbone_app}). The estimate stays positive when adding \texttt{nino34 -> tp} (0.232), adding \texttt{z500 -> sst} (0.146), or removing \texttt{nino34 -> sst} (0.146). Under the backbone, \{\texttt{z500}, \texttt{nino34}\} is also a valid adjustment set; its larger estimate (0.232) agrees in sign but shows that the magnitude is not invariant to the choice among valid sets. Replacing \texttt{z500} with \texttt{t2m} (-0.000) or adjusting for all observed covariates (-0.024) removes the effect. An NDJF-only season also flips the sign (-0.039), so the effect is specific to the full ONDJFM window.

\paragraph{Limitations.} The central limitation is identification. The lag-0 acyclic graph cannot represent ocean--atmosphere feedbacks within a month, and the untested \texttt{sst -> z500} edge would change the estimand's interpretation (Section~\ref{sec:workflow}). Monthly aggregation smooths synoptic storm tracks, so we estimate a macro-scale risk difference rather than atmospheric-river physics \citep{dettiger2011climate}. Evidence comes from a single reanalysis with model-derived precipitation and few extreme events. Natural next steps are cross-checks against other reanalyses (MERRA-2, JRA-55) and gauge- or satellite-based precipitation products, and applying the workflow to long climate-model ensembles, where known model physics and much larger samples would allow the workflow itself to be validated.


\section{Conclusion}

Teleconnection analyses become causal claims only once the estimand, graph, and adjustment set are stated and the estimate is stress-tested. Applying an identification-first workflow to ERA5, we find that warm regional SST anomalies increase ONDJFM extreme-precipitation risk in the Pacific Northwest, with the sign confirmed in a post-2000 holdout. The same workflow shows the effect is absent in California, sensitive to season definition, and erased by broad covariate adjustment. Reporting those boundaries alongside the headline estimate is, we argue, what transparent causal workflows for climate ML should look like.

\section*{Broader impact}

This work provides seasonal risk-screening evidence for Pacific Northwest water managers, flood planners, and reservoir operators. It is intended as a scenario stress-test input under explicit assumptions, not as an operational forecast of individual storms.


\bibliographystyle{plainnat}
\bibliography{references}

@article{hersbach2020era5,
  title = {The {ERA5} global reanalysis},
  author = {Hersbach, Hans and Bell, Bill and Berrisford, Paul and Hirahara, Shoji and Hor{\'a}nyi, Andr{\'a}s and Mu{\~n}oz-Sabater, Joaqu{\'i}n and Nicolas, Julien and Peubey, Carole and Radu, Raluca and Schepers, Dinand and Simmons, Adrian and Soci, Cornel and Abdalla, Saleh and Abellan, Xavier and Balsamo, Gianpaolo and Bechtold, Peter and Biavati, Gionata and Bidlot, Jean and Bonavita, Massimo and De Chiara, Giovanna and Dahlgren, Per and Dee, Dick and Diamantakis, Michail and Dragani, Rossana and Flemming, Johannes and Forbes, Richard and Fuentes, Manuel and Geer, Alan and Haimberger, Leopold and Healy, Sean and Hogan, Robin J. and H{\'o}lm, El{\'i}as and Janiskov{\'a}, Marta and Keeley, Sarah and Laloyaux, Patrick and Lopez, Philippe and Lupu, Cristina and Radnoti, Gabor and de Rosnay, Patricia and Rozum, Iryna and Vamborg, Freja and Villaume, Sebastien and Th{\'e}paut, Jean-No{\"e}l},
  journal = {Quarterly Journal of the Royal Meteorological Society},
  volume = {146},
  number = {730},
  pages = {1999--2049},
  year = {2020},
  doi = {10.1002/qj.3803}
}

@article{runge2019detecting,
  title = {Detecting and quantifying causal associations in large nonlinear time series datasets},
  author = {Runge, Jakob and Nowack, Peer and Kretschmer, Marlene and Flaxman, Seth and Sejdinovic, Dino},
  journal = {Science Advances},
  volume = {5},
  number = {11},
  pages = {eaau4996},
  year = {2019},
  doi = {10.1126/sciadv.aau4996}
}

@article{runge2020discovering,
  title = {Discovering contemporaneous and lagged causal relations in autocorrelated nonlinear time series datasets},
  author = {Runge, Jakob},
  journal = {Proceedings of the Thirty-Sixth Conference on Uncertainty in Artificial Intelligence},
  year = {2020}
}

@article{shimizu2006linear,
  title = {A linear non-Gaussian acyclic model for causal discovery},
  author = {Shimizu, Shohei and Hoyer, Patrik O. and Hyv{\"a}rinen, Aapo and Kerminen, Antti},
  journal = {Journal of Machine Learning Research},
  volume = {7},
  pages = {2003--2030},
  year = {2006}
}

@article{hyvarinen2010estimation,
  title = {Estimation of a structural vector autoregression model using non-Gaussianity},
  author = {Hyv{\"a}rinen, Aapo and Zhang, Kun and Shimizu, Shohei and Hoyer, Patrik O.},
  journal = {Journal of Machine Learning Research},
  volume = {11},
  pages = {1709--1731},
  year = {2010}
}

@book{pearl2009causality,
  title = {Causality: Models, Reasoning and Inference},
  author = {Pearl, Judea},
  edition = {2},
  publisher = {Cambridge University Press},
  year = {2009}
}

@article{rosenbaum1983central,
  title = {The central role of the propensity score in observational studies for causal effects},
  author = {Rosenbaum, Paul R. and Rubin, Donald B.},
  journal = {Biometrika},
  volume = {70},
  number = {1},
  pages = {41--55},
  year = {1983},
  doi = {10.1093/biomet/70.1.41}
}

@article{robins1994estimation,
  title = {Estimation of regression coefficients when some regressors are not always observed},
  author = {Robins, James M. and Rotnitzky, Andrea and Zhao, Lue Ping},
  journal = {Journal of the American Statistical Association},
  volume = {89},
  number = {427},
  pages = {846--866},
  year = {1994},
  doi = {10.1080/01621459.1994.10476818}
}

@inproceedings{econml,
  title = {{EconML}: A Python Package for ML-Based Heterogeneous Treatment Effects Estimation},
  author = {Battocchi, Keith and Dillon, Eleanor and Hei, Maggie and Lewis, Greg and Oka, Paul and Oprescu, Miruna and Syrgkanis, Vasilis},
  booktitle = {NeurIPS 2019 Workshop on Machine Learning and the Physical Sciences},
  year = {2019}
}

@article{kunsch1989jackknife,
  title = {The jackknife and the bootstrap for general stationary observations},
  author = {K{\"u}nsch, Hans R.},
  journal = {The Annals of Statistics},
  volume = {17},
  number = {3},
  pages = {1217--1241},
  year = {1989},
  doi = {10.1214/aos/1176347265}
}

@article{vanderweele2017sensitivity,
  title = {Sensitivity analysis in observational research: introducing the {E}-value},
  author = {VanderWeele, Tyler J. and Ding, Peng},
  journal = {Annals of Internal Medicine},
  volume = {167},
  number = {4},
  pages = {268--274},
  year = {2017},
  doi = {10.7326/M16-2607}
}

@article{ropelewski1986north,
  title = {North American precipitation and temperature patterns associated with the {El Ni{\~n}o/Southern Oscillation}},
  author = {Ropelewski, Chester F. and Halpert, Michael S.},
  journal = {Monthly Weather Review},
  volume = {114},
  number = {12},
  pages = {2352--2362},
  year = {1986},
  doi = {10.1175/1520-0493(1986)114<2352:NAPATP>2.0.CO;2}
}

@article{dettiger2011climate,
  title = {Climate change, atmospheric rivers, and floods in California: a multimodel analysis of storm frequency and magnitude changes},
  author = {Dettinger, Michael},
  journal = {Journal of the American Water Resources Association},
  volume = {47},
  number = {3},
  pages = {514--523},
  year = {2011},
  doi = {10.1111/j.1752-1688.2011.00546.x}
}

@article{kwiatkowski1992testing,
  title = {Testing the null hypothesis of stationarity against the alternative of a unit root: How sure are we that economic time series have a unit root?},
  author = {Kwiatkowski, Denis and Phillips, Peter C. B. and Schmidt, Peter and Shin, Yongcheol},
  journal = {Journal of Econometrics},
  volume = {54},
  number = {1--3},
  pages = {159--178},
  year = {1992},
  doi = {10.1016/0304-4076(92)90104-Y}
}

@article{runge2019inferring,
  title   = {Inferring causation from time series in {Earth} system sciences},
  author  = {Runge, Jakob and Bathiany, Sebastian and Bollt, Erik and Camps-Valls, Gustau and Coumou, Dim and Deyle, Ethan and Glymour, Clark and Kretschmer, Marlene and Mahecha, Miguel D. and Mu{\~n}oz-Mar{\'\i}, Jordi and others},
  journal = {Nature Communications},
  volume  = {10},
  pages   = {2553},
  year    = {2019},
  doi     = {10.1038/s41467-019-10105-3}
}

@article{kretschmer2016using,
  title   = {Using causal effect networks to analyze different {Arctic} drivers of midlatitude winter circulation},
  author  = {Kretschmer, Marlene and Coumou, Dim and Donges, Jonathan F. and Runge, Jakob},
  journal = {Journal of Climate},
  volume  = {29},
  number  = {11},
  pages   = {4069--4081},
  year    = {2016},
  doi     = {10.1175/JCLI-D-15-0654.1}
}

@article{ebertuphoff2012causal,
  title   = {Causal discovery for climate research using graphical models},
  author  = {Ebert-Uphoff, Imme and Deng, Yi},
  journal = {Journal of Climate},
  volume  = {25},
  number  = {17},
  pages   = {5648--5665},
  year    = {2012},
  doi     = {10.1175/JCLI-D-11-00387.1}
}

\newpage
\appendix

\section{Additional diagnostic tables}

\begin{table}[h]
\centering
\small
\caption{Stationarity diagnostics for regional monthly anomaly series ($N=540$ months, 1979--2023). ADF ($H_0$: unit root) rejects for all series ($p < 10^{-3}$). KPSS ($H_0$: level stationarity) at the 5\% level; $p$-values in parentheses (S = stationary, N = non-stationary).}
\label{tab:stationarity_app}
\begin{tabular}{l cc cc}
\toprule
 & \multicolumn{2}{c}{Pacific Northwest} & \multicolumn{2}{c}{California} \\
\cmidrule(lr){2-3}\cmidrule(lr){4-5}
Series & ADF & KPSS & ADF & KPSS \\
\midrule
\texttt{tp}     & S & S ($>$.10) & S & S ($>$.10) \\
\texttt{sst}    & S & N (.024)   & S & S ($>$.10) \\
\texttt{swvl1}  & S & N ($<$.01) & S & N ($<$.01) \\
\texttt{t2m}    & S & N ($<$.01) & S & N ($<$.01) \\
\texttt{z500}   & S & N (.016)   & S & N ($<$.01) \\
\texttt{u850}   & S & S ($>$.10) & S & S ($>$.10) \\
\texttt{v850}   & S & S ($>$.10) & S & S ($>$.10) \\
\texttt{nino34} & S & S ($>$.10) & S & S ($>$.10) \\
\bottomrule
\end{tabular}
\end{table}

\begin{table}[h]
\centering
\small
\caption{Backbone-perturbation sensitivity (IPW risk difference, Pacific Northwest ONDJFM).}
\label{tab:backbone_app}
\begin{tabular}{lrc}
\toprule
Graph variant & IPW risk diff. & Same sign as base \\
\midrule
Base (graph-identified, adjust \texttt{z500})       & 0.146  & --- \\
Add \texttt{nino34 -> tp}                            & 0.232  & yes \\
Add \texttt{z500 -> sst}                             & 0.146  & yes \\
Remove \texttt{nino34 -> sst}                        & 0.146  & yes \\
Override adjust \{\texttt{z500, nino34}\}            & 0.232  & yes \\
Override adjust \{\texttt{z500, t2m}\}               & -0.000 & no \\
Broad observed \{\texttt{z500, nino34, t2m, swvl1}\} & -0.024 & no \\
\bottomrule
\end{tabular}
\end{table}

\begin{table}[h]
\centering
\small
\caption{Falsification and overlap diagnostics for the Pacific Northwest estimand.}
\label{tab:diagnostics_app}
\begin{tabular}{lr}
\toprule
Diagnostic & Value \\
\midrule
Effective sample size ratio (ESS/$n$)  & 0.701 \\
Propensity-score range                 & [0.116, 0.408] \\
99th-percentile IPW weight             & 6.22 \\
Month-shuffle placebo, IPW             & -0.005 \, [-0.101, 0.097] \\
NDJF-only seasonal variant, IPW        & -0.039 \ (sign flip) \\
\bottomrule
\end{tabular}
\end{table}

\newpage
\section{Additional figures}

\begin{figure}[h]
\centering
\includegraphics[width=0.65\linewidth]{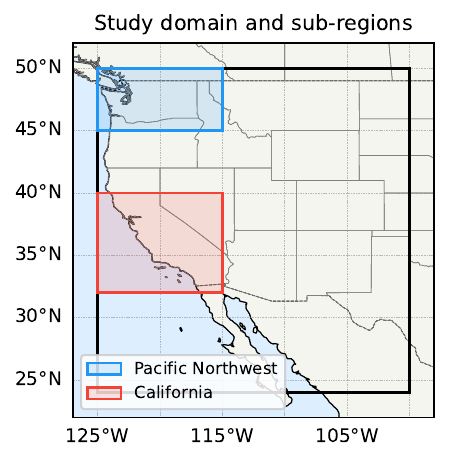}
\caption{Western-US analysis domain (outer black boundary) and regional boxes for the Pacific Northwest (blue) and California (red).}
\label{fig:domain_app}
\end{figure}

\begin{figure}[h]
\centering
\includegraphics[width=\linewidth]{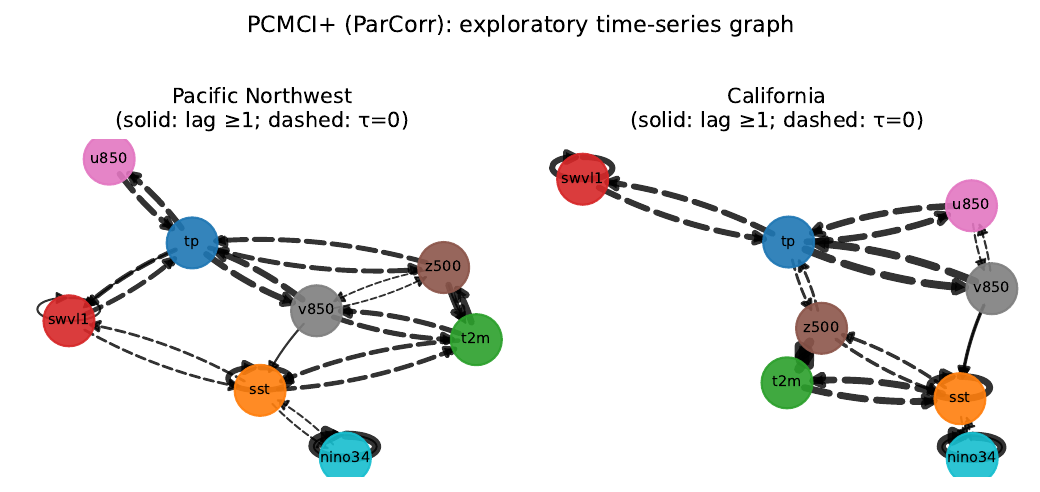}
\caption{PCMCI+ (partial-correlation test) discovery output for each region. Solid edges: lagged links ($\tau \geq 1$); dashed edges: contemporaneous links ($\tau = 0$). These graphs are exploratory input to the projection step (Section~\ref{sec:workflow}), not the adjustment graph.}
\label{fig:pcmci}
\end{figure}

\begin{figure}[h]
\centering
\includegraphics[width=\linewidth]{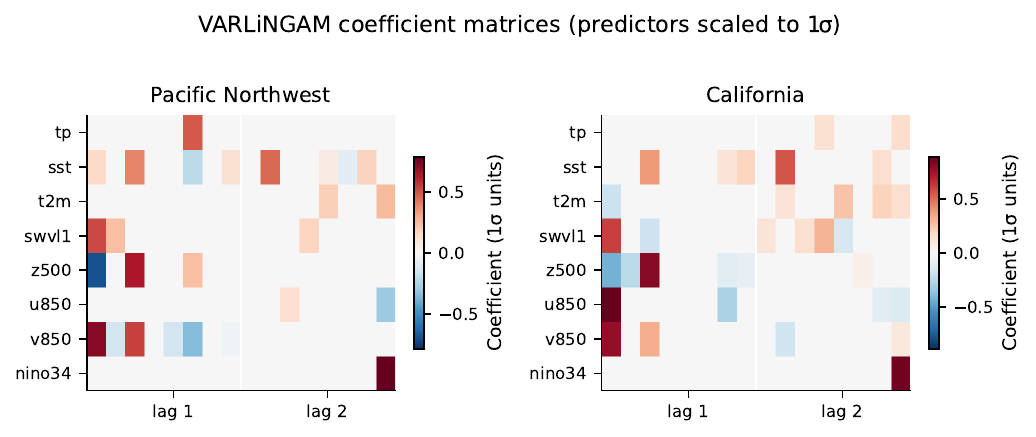}
\caption{VARLiNGAM lagged coefficient matrices (predictors standardized), used as complementary discovery context.}
\label{fig:varlingam}
\end{figure}

\begin{figure}[h]
\centering
\includegraphics[width=\linewidth]{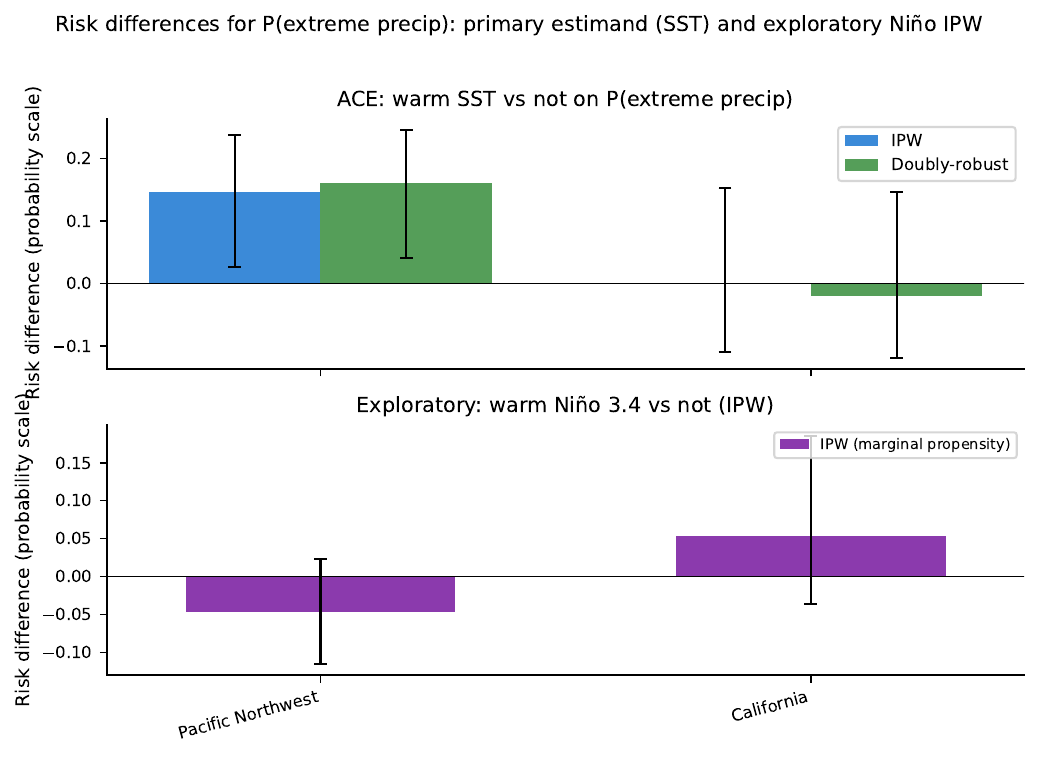}
\caption{Top: average causal effect (ACE) of warm regional SST on extreme-precipitation risk by region (IPW and DR). Bottom: exploratory IPW contrast for warm Ni\~no~3.4 states, shown for context only; it is not the primary estimand.}
\label{fig:ace_contrast}
\end{figure}

\end{document}